\pdfoutput=1

\documentclass[journal]{IEEEtran}

\usepackage{cite}
\usepackage{graphicx}
\usepackage{amsmath,amssymb}
\usepackage{booktabs}
\usepackage{array}  %
\usepackage{multirow}
\usepackage{url}
\usepackage{tikz}
\usepackage{pgfplots}
\pgfplotsset{compat=1.18}
\usetikzlibrary{arrows.meta,positioning,fit,backgrounds,calc}
\graphicspath{{figs/}}
\usepackage{float}
\floatstyle{ruled}
\newfloat{algorithm}{tbp}{loa}
\floatname{algorithm}{Algorithm}
\floatstyle{plain}
\newif\iftase
\tasetrue

\begin{document}

\title{SLOVA: Multi-Task Policy Learning via\\ Visual-Action Alignment for Separating\\ Look-Alike Observations Whose Actions Differ}

\author{Yichen~Wang$^{*}$,
        Yusei~Shuto,
        and~Danilo~Vasconcellos~Vargas%
\thanks{$^{*}$Address all correspondence to this author.}%
\thanks{Yichen Wang and Yusei Shuto are with the Graduate School of
Information Science and Electrical Engineering, Kyushu University, Fukuoka,
Japan (E-mail: \mbox{wang.yichen.350@s.kyushu-u.ac.jp}). Danilo Vasconcellos
Vargas is with the Faculty of Information Science and Electrical Engineering,
Kyushu University, Fukuoka, Japan, and also with MiraiX, Fukuoka, Japan.}}
\hyphenation{Danilo Vasconcellos Vargas Yichen Yusei Shuto MiraiX}
\makeatletter
\let\SLOVA@section\section
\def\section{\par\penalty-100\begingroup
  \dimen@ii\pagegoal \advance\dimen@ii-\pagetotal
  \ifdim 4.25\baselineskip>\dimen@ii
    \ifdim \dimen@ii>\z@ \vfil\fi
    \penalty-\@M
  \fi
  \endgroup
  \global\let\section\SLOVA@section
  \SLOVA@section}
\makeatother

\maketitle

\begin{abstract}
Many multi-task manipulation policies are trained from demonstrations with a
loss on the output of an action head, which also trains the visual encoder
end to end. Observations that look alike can call for different actions, yet
this loss never directly asks the visual features to separate them. We add a
visual-action alignment objective, a contrastive loss between the policy's
visual features and the latent of an action auto-encoder. For each
observation, the objective asks its visual features to identify the
following action chunk among all chunks in a training batch. Its gradient
therefore concentrates on observations that the visual encoder cannot yet
separate but whose actions differ. The objective is training-only and adds
no parameters at deployment. Our policy, SLOVA, reaches 96.2\% average
success on 130 simulated tasks in five LIBERO suites and 95.7\% on
LIBERO-90, the largest suite. In real-world tests on a low-cost arm, it
succeeds in 82.5\% of 160 trials over eight tasks. Removing the objective
lowers the success rate on LIBERO-90 by 6.35 percentage points. These
results suggest that supervising the visual features directly, and not only
through the action head, can raise the success of multi-task imitation
learning.
\end{abstract}

\iftase
{\def\abstractname{Note to Practitioners}
\begin{abstract}
This work concerns robots that learn several manipulation tasks from
demonstrations, such as sorting items into bins in a warehouse or tidying a
kitchen counter, and perform them all with one policy. Camera images can look almost
identical
while the correct motion differs, both between tasks that share objects
and between moments within one task.
Standard training gives the vision part of the policy, which reads the
camera images together with the task instruction, no direct signal to tell
such images apart. We add one during training: at each moment, the vision
part must recognize the motion that followed, among motions from other
moments of the demonstrations. A small network trained on the same
demonstrations encodes these motions, so no extra data, labels or sensors
are needed. Apart from a frozen text encoder, the policy has 8.88M
parameters. Training it from scratch on 90 simulated tasks takes about
5.4~h on a single NVIDIA RTX 3090 GPU. One
limitation concerns camera placement: in simulation, the added signal makes
the policy's success more sensitive to the external camera's position. In real-world use, the camera should therefore keep the position and angle it
had during data collection.
Future work will collect demonstrations from several camera poses, or
synthesize new views, to remove this restriction.
\end{abstract}}

\fi


\section{Introduction}
\label{sec:intro}

\IEEEPARstart{R}{obot} learning has a central goal: a single policy that
performs many manipulation skills from natural-language instructions.
Reaching it would let one arm sort and stack items in warehouses, factories
and homes without task-specific programming.
Multi-task imitation learning pursues this goal by training one
language-conditioned policy on demonstrations of many
tasks~\cite{brohan2023rt1, bharadhwaj2024roboagent, haldar2024baku}. Such a
policy encodes camera images with a visual encoder, often conditioned on the
instruction. A transformer decoder and an action head then map these
features, usually with proprioception, to actions. Many policies predict an
action chunk, the actions of the next several steps at once~\cite{zhao2023act}.

\input{fig_gist}
For such a policy, observations that look almost the same can call for
different actions, and multi-task data contain two kinds of them. Different
tasks set in one scene start from nearly identical images, and only their
instructions tell them apart. Within a task, consecutive frames can differ
only slightly while the action changes, for example at the moment the
gripper should close on an object. To act correctly, the visual features
must separate both kinds of observations. Yet such policies are supervised
only at the action output, whether through regression~\cite{haldar2024baku},
diffusion or flow-matching objectives~\cite{chi2023diffusion, black2024pi0},
or prediction of discrete action tokens~\cite{brohan2023rt1, lee2024vqbet}.
The visual encoder thus learns only from gradients passed back through the
decoder and the action head, and nothing directly asks it to separate these
observations. Pretrained visual encoders~\cite{nair2022r3m, majumdar2023vc1}
and auxiliary losses~\cite{laskin2020curl, zheng2023taco,
brandfonbrener2023inverse, cui2024dynamo} do shape the visual features
directly, but toward other targets (Section~\ref{sec:rw_repr}).\looseness=1

We address this problem with SLOVA (Separating Look-alike Observations via
Visual-action Alignment), a lightweight encoder--decoder policy for
multi-task manipulation (Fig.~\ref{fig:gist}). During training, an auxiliary contrastive
objective, which we call visual-action alignment, pairs the policy's visual
features with the latent of an action auto-encoder. Given a batch of
observations and the action chunks that follow them, the objective asks the
visual features of each observation to identify its own
chunk~\cite{oord2018cpc, chen2020simclr, radford2021clip}. Its gradient
therefore concentrates on observations that the visual encoder cannot yet
separate but whose actions differ~\cite{wang2021behaviour}. SLOVA's encoder
is a ResNet-18 conditioned on the instruction by feature-wise linear
modulation (FiLM)~\cite{perez2018film}.
The decoder is a transformer whose attention is bidirectional within a timestep
(Section~\ref{sec:decoder}), followed by a multilayer perceptron (MLP)
action head that predicts an action chunk.
Apart from the frozen CLIP text encoder~\cite{radford2021clip}, SLOVA has
$8.88$M parameters.

On 130 simulated tasks in the five LIBERO suites~\cite{liu2023libero}, SLOVA
reaches $96.2\%$ average success over three seeds, and $95.7\%$ on
LIBERO-90. In real-world tests on a low-cost arm, it succeeds in $82.5\%$ of
$160$ trials
over eight tasks.

Our contributions are:
\begin{itemize}
\item We propose SLOVA, a lightweight and high-performing policy for
multi-task imitation learning, trained from scratch with visual-action
alignment, a training-only contrastive objective (Section~\ref{sec:method}).
\item We find that the alignment increases the policy's sensitivity to the
external camera's pose; bidirectional attention reduces it, and re-rendering
the demonstrations from varied camera poses repairs it in simulation
(Section~\ref{sec:robust}).
\item We show through simulation experiments, real-world tests and ablation
studies that visual-action alignment improves the success rate of
multi-task imitation learning (Section~\ref{sec:sim}).
\end{itemize}

\section{Related Work}
\label{sec:related}

\subsection{Multi-Task Imitation Learning}
\label{sec:rw_imitation}

Multi-task policies learned by behavior cloning, such as
RT-1~\cite{brohan2023rt1}, map camera images and a language instruction to
actions with a single network.
Much of the progress in this setting has come
from the action head. ACT~\cite{zhao2023act} reduces compounding errors by
predicting action chunks with a conditional variational auto-encoder, and
its multi-task variant MT-ACT~\cite{bharadhwaj2024roboagent} conditions the
policy on language. Diffusion Policy~\cite{chi2023diffusion} and the
flow-matching head of $\pi_0$~\cite{black2024pi0} model multimodal action
distributions, and other heads predict discrete action codes
(Section~\ref{sec:rw_action}). Vision-language-action (VLA) models such as
OpenVLA~\cite{kim2024openvla} and $\pi_0$ start instead from large
pretrained backbones and far more data. We study compact policies trained
from scratch.

Training one network on many tasks can also cause interference between
them. PCGrad~\cite{yu2020pcgrad} projects each task's gradient onto the
normal plane of any other task's gradient that conflicts with it.
Mixture-of-experts designs route inputs to specialized subnetworks, for
efficiency in MoDE~\cite{reuss2025mode} or to reduce interference between
tasks in MoE-ACT~\cite{guo2026moeact}. In all of these designs, the visual
encoder is shaped during policy training only through the loss on the
predicted actions or action tokens.

\begin{figure*}[t]
\centering
\input{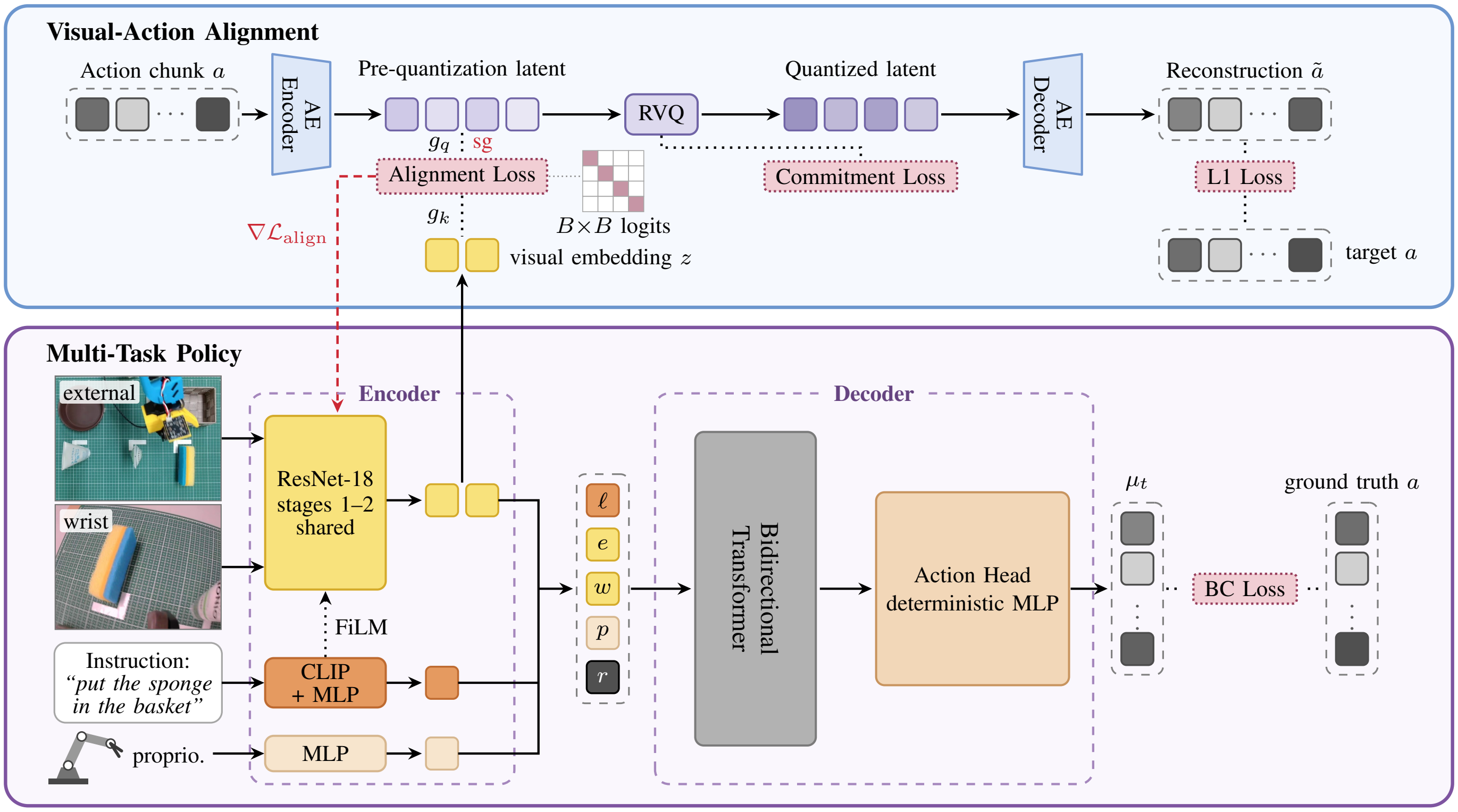}
\caption{Overview of SLOVA. \emph{Bottom:} the deployed multi-task policy, a
FiLM-conditioned ResNet-18 encoder followed by a bidirectional transformer
decoder. \emph{Top:} the visual-action alignment, used only in training. A
symmetric InfoNCE loss aligns the visual embedding $z$ with the
pre-quantization latent of an action auto-encoder (AE). Its gradient (red)
reaches the visual encoder but not the decoder.}
\label{fig:overview}
\end{figure*}

\subsection{Representation Learning for Visuomotor Policies}
\label{sec:rw_repr}

A second line of work improves the visual representation directly.
Pretrained encoders such as R3M~\cite{nair2022r3m} and
VC-1~\cite{majumdar2023vc1} transfer features learned on large image or
video corpora, but they are learned without the robot's actions. A policy
learned from scratch with data augmentation is competitive with such frozen
encoders, whose pretraining data differ from the robot's
domain~\cite{hansen2023scratch}.

\looseness=-1
Auxiliary objectives instead shape the encoder on in-domain data, during or
before policy training. Some ask for invariance. In visual reinforcement
learning, CURL~\cite{laskin2020curl} contrasts augmented views of the same
image. CoVA-IL~\cite{luo2026cova} applies contrastive learning to point
clouds of the target object so that its features become invariant to the
viewpoint. Others model dynamics. In TACO~\cite{zheng2023taco}, the
representation of a state paired with the actions that follow it must
identify the resulting future state. DynaMo~\cite{cui2024dynamo} learns
latent inverse and forward dynamics models on the demonstrations without
their action labels. Inverse-dynamics pretraining predicts the action
between consecutive observations~\cite{brandfonbrener2023inverse}.
For VLA models, the same loss on the visual encoder has
been proposed against state aliasing, in which visually similar states
require different actions~\cite{lee2026aliasing}.

A third group relates observations through behavior.
In reinforcement learning, policy similarity
embeddings~\cite{agarwal2021pse} pull together states whose optimal behavior
is similar. CLASS~\cite{lee2025class} pretrains the encoder with a soft
InfoNCE loss whose positives are observations followed by similar action
sequences.

Closest to our objective are methods that contrast observations with actions
to shape the visual features.
MCR~\cite{jiang2025mcr} aligns image features with the surrounding states
and actions using only one negative, taken from the same trajectory, so
different tasks are never contrasted. Its encoder is pretrained and
frozen.
In concurrent work, AGFT~\cite{hu2026agft} adds image-action and
text-action contrastive terms while fine-tuning a flow-matching VLA policy.
Unlike AGFT, whose action embedding is an output of the policy itself, our
target comes from a separate action auto-encoder.

In generative modeling,
REPA~\cite{yu2025repa} aligns a network's hidden states with features from
a pretrained encoder, which speeds up the training of diffusion
transformers.
Our objective also aligns internal features with an external target, here
the latent of an action auto-encoder (Section~\ref{sec:align}). It asks the
features of a single observation to identify the action chunk that follows
it among all chunks in a batch, during the from-scratch training of a
multi-task policy. Inverse
dynamics needs a second observation for this, and the candidates in TACO
are future states rather than actions. Policy similarity embeddings and
CLASS contrast observations with one another, whereas ours contrasts each
observation with action latents. CLASS also reports robustness to visual
shifts, while our objective makes the policy more sensitive to the pose of
the external camera (Section~\ref{sec:robust}).

\subsection{Action Representations and Contrastive Objectives}
\label{sec:rw_action}

Several policies predict actions in a learned or discrete space.
BeT~\cite{shafiullah2022bet} clusters actions with $k$-means and predicts a
cluster together with a continuous offset. VQ-BeT~\cite{lee2024vqbet}
replaces the clusters with a residual vector quantizer over action chunks,
and QueST~\cite{mete2024quest} encodes chunks into sequences of discrete
skill tokens. FAST~\cite{pertsch2025fast} compresses action chunks with the
discrete cosine transform into tokens for autoregressive
VLA models. LAPA~\cite{ye2025lapa} learns discrete
latent actions between video frames without action labels and pretrains a
policy to predict them.
VITA~\cite{gao2026vita} learns a flow from the visual latent to the latent
of a jointly trained action auto-encoder, whose decoder then outputs the
actions. It also tests a contrastive loss between the two latents.
In each of these, the policy is trained to predict
in the learned space. In our method, the latent of an action auto-encoder in the style of
VQ-BeT serves only as a training target for the visual features. The
deployed policy regresses continuous actions.

CLIP~\cite{radford2021clip} aligns images with their captions through a
symmetric contrastive loss. Our objective takes the same form but pairs
the policy's visual features with action latents. Contrastive losses have
also been used to train
a policy directly. Implicit BC~\cite{florence2022ibc} trains an
energy-based policy with an InfoNCE loss that scores each demonstrated
action against counter-examples sampled from the action space. Its policy
must therefore optimize over actions at inference. Ours instead trains the
visual encoder of an explicit policy, which needs no optimization at
inference.

\section{Method}
\label{sec:method}

SLOVA is a multi-task policy for language-conditioned robotic manipulation.
Fig.~\ref{fig:overview} gives an overview of SLOVA. Its encoder and
decoder are similar to those of BAKU~\cite{haldar2024baku}. A visual-action
alignment objective acts on the visual encoder to
separate observations that look alike but call for different actions.

\subsection{Preliminaries}
\label{sec:prelim}

\paragraph*{Problem formulation}
We learn a single policy for many tasks from a dataset $\mathcal{D}$ of
demonstrations, each paired
with a natural-language instruction $\ell$. At time $t$ the policy observes
$o_t = (v^{\mathrm{ext}}_t, v^{\mathrm{wri}}_t, p_t)$: an image from an
external camera, an image from a wrist camera and the robot's
proprioception. From $o_t$ and $\ell$ it predicts a chunk of the next $H$
actions.
The demonstrated chunk is $a_t \in \mathbb{R}^{H \times d_a}$, where $d_a$ is
the action dimension. We write
the policy as $\pi = h \circ f$, where the encoder $f$ embeds the
observation and the instruction as tokens and the decoder $h$ maps them to
an action chunk.
We write $z_t$ for the visual part of the encoder's output, the
concatenated embeddings of the two camera views.

\paragraph*{Behavior cloning objective}
The policy's action head returns a
normal distribution whose mean is $\mu_t = h(f(o_t, \ell))$ and whose
standard deviation is fixed at $0.1$. The policy is trained on the negative
log-likelihood of the demonstrated chunk, averaged over its $H d_a$ entries.
This loss reduces exactly to a scaled mean squared error,
\begin{equation}
\mathcal{L}_{\mathrm{BC}} = \frac{50}{H d_a}\,\lVert \mu_t - a_t \rVert^2
  + \mathrm{const}.
\label{eq:bc}
\end{equation}

\subsection{Encoder}
\label{sec:encoder}

The encoder $f$ embeds each input as its own token. A ResNet-18 truncated
after its second stage is shared by the two camera views. A spatial softmax
over its feature map and a linear projection then embed each image as one
token. A two-layer MLP embeds the proprioception as one token.

\paragraph*{FiLM conditioning}
The instruction conditions this visual encoder through
FiLM~\cite{perez2018film}. CLIP's frozen text
encoder~\cite{radford2021clip} embeds the instruction, and a learned
two-layer MLP projects this embedding to a vector $c$. We write $F$ for the
feature map output by a residual block. After each of the encoder's four
residual blocks (two per stage), $F$ is replaced by
\begin{equation}
\mathrm{FiLM}(F) = (1 + \gamma) \odot F + \beta,
\qquad
[\beta; \gamma] = W c + b,
\label{eq:film}
\end{equation}
where $\odot$ is the element-wise product, and $W$ and $b$ are learned
separately for each block. The scale $\gamma$ and the shift $\beta$ have one
entry per channel of $F$ and are broadcast over its spatial positions. With
$\gamma = \beta = 0$ the layer leaves $F$ unchanged. Because $\gamma$ and
$\beta$ depend on $c$, the same image yields different features under
different instructions.
The decoder takes the same projected vector $c$ as its instruction token.

\subsection{Decoder}
\label{sec:decoder}

For the decoder $h$, we adopt a GPT-style transformer~\cite{radford2018gpt},
but with bidirectional attention. The action head on top of it follows the
design of BAKU~\cite{haldar2024baku}. Observation history is
disabled, so the transformer attends over five tokens: the instruction
$\ell$, the camera tokens $e$ and $w$, the proprioceptive token $p$ and a
learned readout token $r$. The instruction is supplied once as a leading
prompt, and the readout comes last. A linear layer first maps each token to
the width of the transformer (Table~\ref{tab:hparams}).
The action head, an MLP, maps the transformer's output at the readout position to the mean $\mu_t$
of the action chunk and is trained by $\mathcal{L}_{\mathrm{BC}}$.

\paragraph*{Bidirectional attention}
\label{sec:mask}
A GPT-style transformer applies a lower-triangular mask over the whole
token sequence. Within a single timestep, however, the tokens are different
modalities with no inherent ordering. A causal mask still fuses them in one
direction only, which makes their intermediate representations asymmetric.
We therefore make attention bidirectional within a timestep and keep it
causal across timesteps. With observation history disabled, the three
observation tokens and the readout then attend to every token of the
sequence, while the instruction token still attends only to itself. The
change adds no parameters and recovers part of the robustness to large
shifts of the external camera that is lost to the alignment objective
(Section~\ref{sec:robust}).

\subsection{Visual-Action Alignment Objective}
\label{sec:align}

\begin{algorithm}[t]
\caption{SLOVA Training}
\label{alg:train}
\small
\rightskip=0pt plus 2em\relax
\newcounter{slovaline}%
\newlength\slovaiow\settowidth\slovaiow{\textbf{Output:}\enspace}%
\newcommand*\slovaio[2]{\par\noindent\hangindent=\slovaiow\hangafter=1%
  \makebox[\slovaiow][l]{\textbf{#1}}#2\par}%
\newcommand*\slovaln[2][0]{\par\refstepcounter{slovaline}%
  \parfillskip=0pt plus 1fil\leftskip=\dimexpr1.9em+#1em\relax\noindent
  \llap{\footnotesize\arabic{slovaline}:\hspace{0.5em}\hspace{#1em}}#2\par}%
\newcommand*\slovacm[1]{\unskip\nobreak\hfil\penalty50\hskip1em\hbox{}%
  \nobreak\hfil\mbox{$\triangleright$~#1}\parfillskip=0pt\relax}%
\slovaio{Input:}{demonstrations $\mathcal{D}$; encoder $f$, decoder $h$;
  action auto-encoder ($E$, RVQ, $D$); heads $g_q$, $g_k$; $\tau$,
  $\lambda$}
\slovaio{Output:}{deployed policy $\pi = h \circ f$}
\vspace{1pt}
\slovaln{\textbf{for} each training step \textbf{do}}
\slovaln[1]{Sample a minibatch $\{(o_i, \ell_i, a_i)\}_{i=1}^{B}$ from
  $\mathcal{D}$}
\slovaln[1]{Update the auto-encoder on $\{a_i\}$ by
  \eqref{eq:ae_loss} with its own optimizer}
\slovaln[1]{$z_i \leftarrow$ visual part of $f(o_i, \ell_i)$;\enspace
  $\mu_i \leftarrow h(f(o_i, \ell_i))$}
\slovaln[1]{$\mathcal{L}_{\mathrm{BC}} \leftarrow$
  \eqref{eq:bc}, averaged over the minibatch}
\slovaln[1]{$q_i, k_i \leftarrow$ \eqref{eq:align_qk} from
  $x_i = E(a_i)$ and $z_i$}
\slovaln[1]{$\mathcal{L}_{\mathrm{align}} \leftarrow$
  \eqref{eq:align_loss} over the $B \times B$ logits}
\slovaln[1]{Take one gradient step on $f$, $h$, $g_q$, $g_k$ for
  $\mathcal{L}_{\mathrm{BC}} + \lambda \mathcal{L}_{\mathrm{align}}$
  \slovacm{crop, schedule: Table~\ref{tab:hparams}}}
\slovaln[1]{Update the EMA copy of $f$ and $h$}
\slovaln{\textbf{end for}}
\slovaln{Discard the auto-encoder, $g_q$ and $g_k$
  \slovacm{not deployed}}
\slovaln{\textbf{return} $\pi = h \circ f$ with the EMA weights}
\end{algorithm}

\begin{figure}[t]
\centering
\begin{tikzpicture}[x=1cm, y=1cm, font=\footnotesize]
\definecolor{lossD}{RGB}{152,62,92}\definecolor{grad}{RGB}{204,40,52}%
\definecolor{org}{RGB}{229,154,96}\definecolor{orgD}{RGB}{190,106,48}%
\definecolor{trp}{RGB}{222,232,248}\definecolor{trpD}{RGB}{118,154,210}%
\definecolor{yel}{RGB}{248,226,124}\definecolor{yelD}{RGB}{212,170,42}%
\definecolor{gb}{RGB}{208,208,208}\definecolor{gc}{RGB}{162,162,162}%
\def\c{0.55}\def\mx{1.55}\def\my{3.2}%
\def\slobs#1#2#3#4{%
  \draw[rounded corners=1.5pt, fill=black!4, draw=black!45, line width=0.45pt]
    ({#1-0.40},{#2-0.23}) rectangle ({#1+0.40},{#2+0.23});
  \if#3a
    \filldraw[fill=org, draw=orgD, line width=0.4pt]
      ({#1-0.30+#4},{#2+0.03}) arc[start angle=180, end angle=360, radius=0.11]
      -- cycle;
    \filldraw[fill=gb, draw=gc, line width=0.4pt]
      ({#1+0.17},{#2-0.07}) ellipse[x radius=0.15, y radius=0.07];
  \else
    \filldraw[fill=trp, draw=trpD, line width=0.4pt]
      ({#1-0.29},{#2-0.13}) rectangle ++(0.22,0.22);
    \filldraw[fill=yel, draw=yelD, line width=0.4pt]
      ({#1+0.18},{#2-0.03}) circle[radius=0.08];
  \fi}%
\def\slact#1#2#3{%
  \draw[black!50, dashed, rounded corners=2pt, line width=0.45pt]
    ({#1-0.23},{#2-0.17}) rectangle ({#1+0.23},{#2+0.17});
  \draw[-{Stealth[length=1.3mm,width=1.2mm]}, line width=0.75pt, black!75]
    ($({#1},{#2})+(#3+180:0.13)$) -- ($({#1},{#2})+(#3:0.13)$);}%
\foreach \i in {1,...,4}{\foreach \j in {1,...,4}{%
  \filldraw[fill=white, draw=black!35, line width=0.3pt]
    ({\mx+(\j-1)*\c},{\my-(\i-1)*\c}) rectangle ++(\c,-\c);}}
\foreach \i in {1,...,4}{%
  \filldraw[fill=lossD!55, draw=black!35, line width=0.3pt]
    ({\mx+(\i-1)*\c},{\my-(\i-1)*\c}) rectangle ++(\c,-\c);}
\filldraw[fill=grad!85, draw=black!35, line width=0.3pt]
  ({\mx+\c},\my) rectangle ++(\c,-\c);
\filldraw[fill=grad!22, draw=black!35, line width=0.3pt]
  ({\mx+2*\c},\my) rectangle ++(\c,-\c);
\node[text=grad, font=\footnotesize\bfseries] at ({\mx+3.5*\c},{\my-0.5*\c}) {0};
\draw[grad, line width=0.9pt, rounded corners=1.5pt]
  ({\mx-0.03},{\my+0.03}) rectangle ({\mx+4*\c+0.03},{\my-\c-0.03});
\foreach \i/\s/\d in {1/a/0, 2/a/0.035, 3/b/0, 4/a/-0.035}{%
  \slobs{0.70}{\my-(\i-0.5)*\c}{\s}{\d}
  \node at (1.33,{\my-(\i-0.5)*\c}) {$k_{\i}$};}
\foreach \j/\a in {1/0, 2/180, 3/90, 4/0}{%
  \slact{\mx+(\j-0.5)*\c}{3.58}{\a}
  \node at ({\mx+(\j-0.5)*\c},3.96) {$q_{\j}$};}
\node[rotate=90] at (0.08,{\my-2*\c}) {observations};
\node[anchor=east, align=right] at (1.43,3.58) {action\\[-1pt]chunks};
\node at ({\mx+2*\c},{\my-4*\c-0.2}) {$k_i^{\top} q_j/\tau$};
\draw[grad, line width=0.8pt, -{Stealth[length=1.6mm,width=1.4mm]}]
  ({\mx+4*\c+0.06},{\my-0.5*\c}) -- (4.13,{\my-0.5*\c});
\draw[rounded corners=3pt, draw=grad!55, line width=0.6pt]
  (4.16,0.50) rectangle (8.6,3.33);
\node[anchor=north west, align=left, inner sep=0] at (4.28,3.22)
  {Gradient on $k_1$ from \eqref{eq:align_grad}: weight\\[1pt]
   $\alpha_{1j}\lVert q_j - q_1\rVert$ of chunk $j$};
\filldraw[fill=grad!85, draw=black!35, line width=0.3pt]
  (4.30,2.09) rectangle ++(0.3,0.3);
\node[anchor=west, align=left, inner sep=0] at (4.72,2.24)
  {$j{=}2$\enspace\textbf{large}: looks like obs.~1,\\[-1pt]other action};
\filldraw[fill=grad!22, draw=black!35, line width=0.3pt]
  (4.30,1.41) rectangle ++(0.3,0.3);
\node[anchor=west, align=left, inner sep=0] at (4.72,1.56)
  {$j{=}3$\enspace\textbf{small}: looks different,\\[-1pt]so $\alpha_{13}$ is small};
\filldraw[fill=white, draw=black!35, line width=0.3pt]
  (4.30,0.73) rectangle ++(0.3,0.3);
\node[text=grad, font=\footnotesize\bfseries] at (4.45,0.88) {0};
\node[anchor=west, align=left, inner sep=0] at (4.72,0.88)
  {$j{=}4$\enspace\textbf{zero}: obs.~1's action,\\[-1pt]$q_4 = q_1$, though it looks alike};
\end{tikzpicture}
\caption{Illustration of where the alignment gradient goes, for a batch of
four. Observations 1, 2 and~4 show one scene, slightly shifted, and
observation~3 another. Arrows give each chunk's motion, so chunks 1 and~4
are the same action. Row~$i$ pairs observation~$i$ with every chunk; the
diagonal holds the positives. Red shading in row~1 gives each chunk's
weight in the gradient on $k_1$, from \eqref{eq:align_grad}.}
\label{fig:align_weight}
\end{figure}
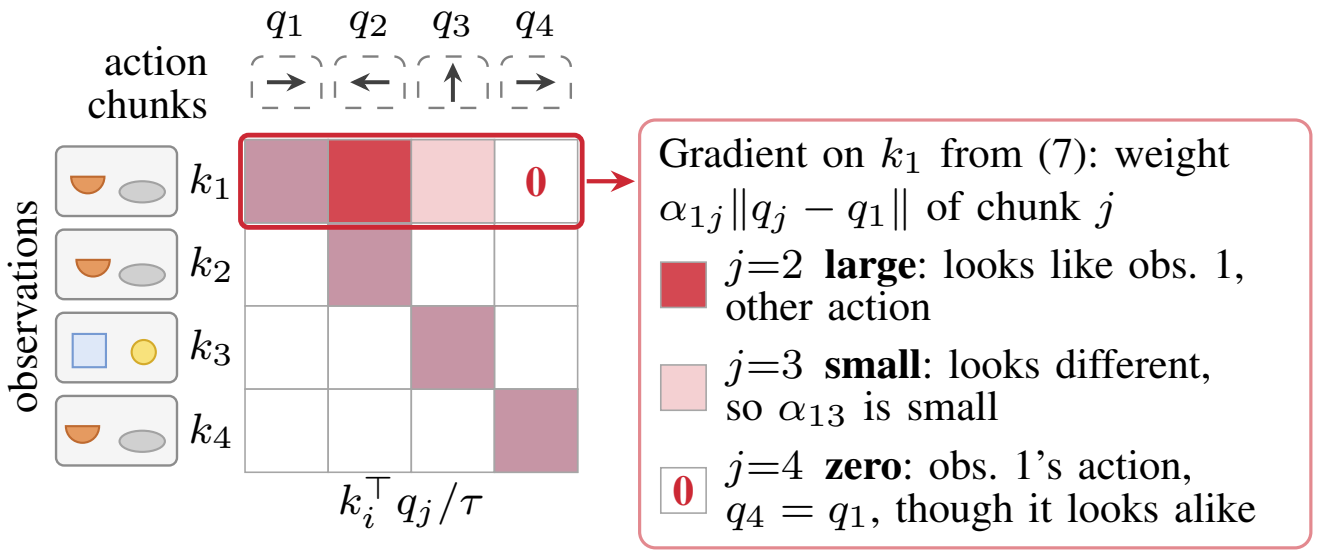
\begin{table*}[t]
\caption{Configuration of SLOVA on LIBERO-90. Section~\ref{sec:protocol}
gives the changes for the real-world experiments.}
\label{tab:hparams}
\centering
\footnotesize
\setlength{\tabcolsep}{3pt}
\setlength{\extrarowheight}{1pt}
\begin{minipage}[t]{8.6cm}
\begin{tabular}[t]{@{}>{\raggedright\arraybackslash}p{2.35cm}%
>{\raggedright\arraybackslash}p{6.0cm}@{}}
\toprule
\multicolumn{2}{@{}l}{\emph{Policy}} \\
Camera images & two views, $128 \times 128$ \\
Visual encoder & ResNet-18, FiLM; spatial softmax, 256 keypoints \\
Text encoder & CLIP ViT-B/32 \\
Token width & 512 \\
Transformer & 8 layers, 4 heads, width 256, dropout 0.1 \\
Attention mask & bidirectional within a step \\
Action head & MLP, two hidden layers of width 256, tanh output \\
$H$, $d_a$ & 10, 7 \\
\midrule
\multicolumn{2}{@{}l}{\emph{Training}} \\
Optimizer & AdamW, learning rate $6\times10^{-4}$ (peak) \\
Schedule & 5k-step warmup, cosine to $0.1\times$ \\
Batch, steps & 384, 100k \\
Random crop & 8-pixel padding \\
\bottomrule
\end{tabular}
\end{minipage}\hfill
\begin{minipage}[t]{8.6cm}
\begin{tabular}[t]{@{}>{\raggedright\arraybackslash}p{2.35cm}%
>{\raggedright\arraybackslash}p{6.0cm}@{}}
\toprule
\multicolumn{2}{@{}l}{\emph{Alignment}} \\
$E$, $D$ & three-layer MLPs, width 128 \\
Latent $x$ & 256-dimensional \\
RVQ & 2 codebooks of $K = 16$ \\
Codebook update & EMA, decay $0.8$ \\
Commitment $\eta$ & 5 \\
AE optimizer & Adam, learning rate $10^{-3}$ \\
$g_q$, $g_k$ & two-layer MLPs, width 256 \\
Shared space & 128-dimensional \\
Head optimizer & AdamW, learning rate $6\times10^{-4}$, no schedule \\
$\tau$, $\lambda$ & $0.07$, $1$ \\
\midrule
\multicolumn{2}{@{}l}{\emph{Evaluation}} \\
Policy weights & EMA, decay $0.9999$ \\
Chunk execution & temporal aggregation~\cite{zhao2023act}, weights
$e^{-0.01 i}$ \\
\bottomrule
\end{tabular}
\end{minipage}
\end{table*}

We leave $\mathcal{L}_{\mathrm{BC}}$ untouched and add an
auxiliary objective that acts on the visual encoder directly. It has two
parts, shown in the top panel of Fig.~\ref{fig:overview}. An action
auto-encoder (AE) encodes each action chunk into a latent, and an alignment
loss pairs this latent with the visual embedding of the same sample.

\paragraph*{Action auto-encoder}
The AE is the residual VQ-VAE of VQ-BeT~\cite{lee2024vqbet}. Its encoder
$E$, a three-layer MLP, maps the action chunk
$a \in \mathbb{R}^{H \times d_a}$, flattened into a vector, to the
pre-quantization latent $x = E(a)$. Only $x$ enters the alignment loss. The
rest of the AE, a residual vector quantizer (RVQ) and a decoder, serves only
to train $E$. The RVQ quantizes $x$ in two stages, each with its own codebook
$\{u^{(m)}_n\}_{n=1}^{K}$, $m = 1, 2$. Starting from the residual
$\rho^{(0)} = x$, stage $m$ selects the nearest entry of its codebook and
passes on what is left,
\begin{equation}
\begin{aligned}
n_m &= \arg\min_{n} \big\lVert \rho^{(m-1)} - u^{(m)}_n \big\rVert_2,\\
\rho^{(m)} &= \rho^{(m-1)} - u^{(m)}_{n_m},
\end{aligned}
\label{eq:rvq}
\end{equation}
and the quantized latent is $\hat{x} = u^{(1)}_{n_1} + u^{(2)}_{n_2}$. The
decoder $D$, with the same structure as $E$, maps $\hat{x}$ to the
reconstruction $\tilde{a} = D(\hat{x})$. The AE is trained with an L1
reconstruction loss and a commitment loss that pulls each residual toward
its selected codebook entry. With $\mathrm{sg}$ denoting the stop-gradient,
the AE loss is
\begin{equation}
\mathcal{L}_{\mathrm{AE}} = \lVert \tilde{a} - a \rVert_1
  + \eta \sum_{m=1}^{2}
    \big\lVert \rho^{(m-1)} - \mathrm{sg}\big(u^{(m)}_{n_m}\big) \big\rVert_2^2 ,
\label{eq:ae_loss}
\end{equation}
where $\eta$ weights the commitment loss and both terms are averaged over
their elements. The straight-through estimator passes the gradient of the
L1 loss across the quantizer to $E$. Each codebook entry is updated as an
exponential moving average (EMA) of the residuals assigned to it rather than by
gradient. The AE has its own optimizer and is updated once per training
step on the action chunks of the minibatch.

\paragraph*{Alignment loss}
Training draws minibatches of $B$ samples $(o_i, \ell_i, a_i)$. For
sample $i$, the alignment pairs the pre-quantization latent $x_i = E(a_i)$
with the visual embedding $z_i$
(Section~\ref{sec:prelim}). Two
projection heads~\cite{chen2020simclr}, both two-layer MLPs, map them into
a shared space: $g_q$ receives the latent through a
stop-gradient, and $g_k$ receives the visual embedding. Both outputs are
normalized to unit length,
\begin{equation}
q_i = \frac{g_q(\mathrm{sg}\,x_i)}{\lVert g_q(\mathrm{sg}\,x_i) \rVert},
\qquad
k_i = \frac{g_k(z_i)}{\lVert g_k(z_i) \rVert}.
\label{eq:align_qk}
\end{equation}
Their scaled cosine similarities $s_{ij} = k_i^{\top} q_j / \tau$,
with temperature $\tau$, form the $B \times B$ logits of
Fig.~\ref{fig:overview}, whose diagonal holds the matching pairs. The
objective is an InfoNCE loss~\cite{oord2018cpc} in the symmetric form used
by CLIP~\cite{radford2021clip}, a cross-entropy over each row and each
column of the logits:
\begin{equation}
\mathcal{L}_{\mathrm{align}} = -\frac{1}{2B} \sum_{i=1}^{B} \left[
  \log \frac{\exp(s_{ii})}{\sum_{j} \exp(s_{ij})}
  + \log \frac{\exp(s_{ii})}{\sum_{j} \exp(s_{ji})} \right].
\label{eq:align_loss}
\end{equation}
The full objective is $\mathcal{L} = \mathcal{L}_{\mathrm{BC}} + \lambda
\mathcal{L}_{\mathrm{align}}$; Section~\ref{sec:coef} examines how the
result depends on $\lambda$.

\paragraph*{Gradient analysis}
The first term asks the features of each observation to identify the chunk
that follows it among all $B$ chunks in the batch. For observation $i$ this
term is $\mathcal{L}_i = -\log \alpha_{ii}$, where $\alpha_{ij} = \exp(k_i^{\top} q_j/\tau) /
\sum_{l} \exp(k_i^{\top} q_l/\tau)$ is the probability that the features of
observation $i$ assign to chunk $j$. As for any InfoNCE
loss~\cite{wang2021behaviour}, its gradient is
\begin{equation}
\frac{\partial \mathcal{L}_i}{\partial k_i}
  = \frac{1}{\tau} \sum_{j \neq i} \alpha_{ij}\,(q_j - q_i).
\label{eq:align_grad}
\end{equation}
Chunk $j$ contributes in proportion to $\alpha_{ij}$ and to how far its
latent $q_j$ lies from $q_i$. A chunk whose latent equals $q_i$ therefore
contributes nothing, however similar the two observations are.
Training
pulls the features of each observation toward the latent of its own chunk,
so $\alpha_{ij}$ becomes large when the visual encoder gives observations
$i$ and $j$ similar features. The gradient therefore concentrates on
observations that the visual encoder cannot yet separate but whose actions
differ, and it shrinks as they become separated. These are the hard
negatives that contrastive losses weight most
heavily~\cite{wang2021behaviour}. Fig.~\ref{fig:align_weight}
illustrates these weights on a batch of four.
The second term asks the latent of each chunk to identify its own
observation. Its gradient on $k_i$ has the form of \eqref{eq:align_grad},
with $\alpha_{ij}$ replaced by the probability that the latent of chunk $j$
assigns to observation $i$, plus a term along $q_i$.
An alternative, a regression from $z_i$ to $\mathrm{sg}\,x_i$, would ask
the visual features to predict the latent itself. The contrastive loss asks only that
they tell their own chunk from the others in the batch~\cite{oord2018cpc}.

\paragraph*{Training and deployment}
The stop-gradient keeps the alignment from updating the AE,
which is trained only by $\mathcal{L}_{\mathrm{AE}}$. Within the policy,
the alignment's gradient reaches the visual encoder and, through $c$ in
\eqref{eq:film}, the instruction projection, but never the decoder $h$
(Fig.~\ref{fig:overview}). The AE and the projection heads are
discarded after training, so the deployed policy keeps the same
parameters, computation and interface as a policy trained without the
alignment. Algorithm~\ref{alg:train} lists the
training procedure.

\section{Experimental Results and Analysis}
\label{sec:sim}

To evaluate SLOVA, we conduct multi-task experiments on the LIBERO benchmark
and in the real world. This section includes four parts: (1) a comparison
between SLOVA and representative baselines; (2) ablation studies of its
components; (3) its robustness to camera and initial-joint-state perturbations;
and (4) real-world multi-task manipulation experiments.

\subsection{Simulation Results}
\label{sec:setup}

\subsubsection{Experimental Setup and Baselines}
\label{sec:baselines}
\begin{table*}[t]
\caption{Success rate (\%) on the five LIBERO suites, mean $\pm$ s.d.\ over
three seeds for the methods we train. Baselines marked with $^\dagger$ are
cited from published papers. The last column is the mean over all 130
tasks, computed before rounding.}
\label{tab:suites}
\centering
\begin{tabular*}{\textwidth}{@{\extracolsep{\fill}}lcccccc@{}}
\toprule
Method & LIBERO-90 & LIBERO-LONG & LIBERO-GOAL & LIBERO-SPATIAL & LIBERO-OBJECT
  & All 130 tasks \\
\midrule
Octo~\cite{octo2024}$^\dagger$               & --     & $51.1$ & $84.6$ & $78.9$ & $85.7$ & -- \\
OpenVLA~\cite{kim2024openvla}$^\dagger$      & --     & $53.7$ & $79.2$ & $84.7$ & $88.4$ & -- \\
$\pi_0$~\cite{black2024pi0}$^\dagger$        & --     & $85.2$ & $95.8$ & $96.8$ & $98.8$ & -- \\
OpenVLA-OFT~\cite{kim2025oft}$^\dagger$     & --     & $94.5$ & $\mathbf{97.9}$ & $97.6$ & $98.4$ & -- \\
LAFM~\cite{machado2026lafm}$^\dagger$       & $93.0$ & $92.3$ & $97.2$ & $97.2$ & $99.2$ & $94.1$ \\
\midrule
MT-ACT~\cite{bharadhwaj2024roboagent}    & $59.9 \pm 1.2$ & $45.8 \pm 2.1$ & $72.2 \pm 1.4$ & $63.2 \pm 2.3$ & $59.2 \pm 1.9$ & $60.0 \pm 0.9$ \\
Diffusion Policy~\cite{chi2023diffusion} & $68.3 \pm 0.7$ & $57.0 \pm 2.7$ & $93.2 \pm 0.6$ & $86.4 \pm 2.0$ & $95.2 \pm 2.5$ & $72.8 \pm 0.6$ \\
QueST~\cite{mete2024quest}               & $88.7 \pm 0.4$ & $70.0 \pm 1.0$ & $76.6 \pm 1.0$ & $78.8 \pm 0.4$ & $47.4 \pm 0.9$ & $82.4 \pm 0.3$ \\
MoDE~\cite{reuss2025mode} (pretrained)   & $94.8 \pm 1.1$ & $\mathbf{94.6} \pm 1.5$ & $95.6 \pm 0.4$ & $\mathbf{98.4} \pm 0.4$ & $98.8 \pm 0.9$ & $95.4 \pm 0.8$ \\
BAKU~\cite{haldar2024baku}               & $88.5 \pm 0.9$ & $86.1 \pm 0.2$ & $95.0 \pm 0.6$ & $96.0 \pm 0.7$ & $98.4 \pm 0.3$ & $90.2 \pm 0.6$ \\
\midrule
SLOVA (ours) & $\mathbf{95.7} \pm 0.4$ & $94.5 \pm 1.0$ & $96.9 \pm 0.6$ & $97.5 \pm 0.4$ & $\mathbf{99.7} \pm 0.2$ & $\mathbf{96.2} \pm 0.2$ \\
\bottomrule
\end{tabular*}
\end{table*}
We evaluate on the 130 tasks of all five LIBERO
suites~\cite{liu2023libero}. LIBERO-90 is the main setting. LIBERO-LONG,
ten long-horizon tasks, is a second suite with a different task
distribution, and the other ten-task suites, LIBERO-GOAL, LIBERO-SPATIAL and
LIBERO-OBJECT, complete the benchmark.
Our primary baseline is BAKU~\cite{haldar2024baku} at its published
configuration.
We also compare with MoDE~\cite{reuss2025mode},
MT-ACT~\cite{bharadhwaj2024roboagent}, Diffusion
Policy~\cite{chi2023diffusion} and QueST~\cite{mete2024quest} on all five
suites, each trained with the settings published for it.
On the four ten-task suites we also report four VLA
models, Octo~\cite{octo2024}, OpenVLA~\cite{kim2024openvla},
$\pi_0$~\cite{black2024pi0} and OpenVLA-OFT~\cite{kim2025oft}, with
published results. Octo's results are taken
from~\cite{kim2024openvla} and $\pi_0$'s from~\cite{kim2025oft}.
Octo and OpenVLA use only the external camera, and $\pi_0$ and OpenVLA-OFT
use the same three inputs as our method.
LAFM~\cite{machado2026lafm}, a flow-matching policy trained without VLA
pretraining, is reported on all five suites with the results of its paper.

\label{sec:train}

Table~\ref{tab:hparams} lists the configuration of SLOVA on LIBERO-90; on
the other four suites it is trained for 30k steps.
All baselines we run are trained from scratch, except MoDE, which is
fine-tuned from its pretrained weights; text encoders stay frozen, as
published. All variants of our method are trained from scratch on a single
NVIDIA RTX 3090 GPU, where 100k steps on LIBERO-90 take about 5.4~h with
or without the alignment.
Each method we train is run at three seeds on all five suites. MoDE is
evaluated with its published protocol. All other policies we train use images
rendered at the benchmark's own $128\times128$ resolution from the external
and wrist cameras. Each of them is evaluated from the 50 initial states
LIBERO provides per task, as in the benchmark's protocol.
Unless
stated otherwise, every number is the mean over three seeds.\looseness=1

\subsubsection{Performance and Baseline Comparison}
\label{sec:main}

As shown in Table~\ref{tab:suites}, the four VLA models fall into two
groups on the four ten-task suites. Octo and OpenVLA average $75.1\%$ and
$76.5\%$ and are weakest on LIBERO-LONG, at $51.1\%$ and $53.7\%$, while
$\pi_0$ and OpenVLA-OFT reach $94.2\%$ and $97.1\%$.
Among the methods evaluated on all 130 tasks, MT-ACT and Diffusion Policy
are the two weakest, at $60.0\%$ and $72.8\%$. MoDE is the strongest
baseline, at $95.4\%$, followed by LAFM at $94.1\%$,
BAKU~\cite{haldar2024baku} at $90.2\%$ and QueST at $82.4\%$.

Our method reaches
$96.2\%$ over the 130 tasks, $0.8$ percentage points (pp) above MoDE,
$6.0$~pp above BAKU and $13.8$~pp above QueST. Over the four ten-task
suites, it reaches $97.2\%$, on par with OpenVLA-OFT.
It has the highest success on LIBERO-90 and LIBERO-OBJECT. On LIBERO-GOAL,
OpenVLA-OFT is $1.0$~pp higher, and on LIBERO-SPATIAL and LIBERO-LONG, MoDE
is $0.9$ and $0.1$~pp higher.

Over BAKU, our method gains $7.2$~pp on
LIBERO-90, from $88.5\%$ to $95.7\%$. On LIBERO-LONG it gains
$8.4$~pp, from $86.1\%$ to $94.5\%$.

\subsection{Ablation Study}
\label{sec:ablation}
Table~\ref{tab:main} changes one part of SLOVA at a time and keeps the rest,
including the training setup of Table~\ref{tab:hparams}. Each policy is
trained with three seeds and evaluated on all 90 tasks of LIBERO-90 with 50
rollouts per task.

\begin{table}[t]
\caption{Ablation on LIBERO-90: success rate (\%), mean $\pm$ s.d.\ over
three seeds. $\Delta$ is the change from SLOVA in pp.}
\label{tab:main}
\centering
\begin{tabular}{lcc}
\toprule
 & LIBERO-90 & $\Delta$ \\
\midrule
SLOVA ($\lambda = 1$)         & $95.72 \pm 0.41$ & -- \\
\midrule
w/o alignment ($\lambda = 0$) & $89.37 \pm 0.81$ & $-6.35$ \\
$\lambda = 0.5$               & $94.79 \pm 0.80$ & $-0.93$ \\
$\lambda = 2$                 & $95.78 \pm 0.91$ & $+0.06$ \\
alignment $\rightarrow$ inverse dynamics & $90.09 \pm 2.35$ & $-5.63$ \\
frozen auto-encoder           & $95.16 \pm 0.93$ & $-0.56$ \\
auto-encoder $\rightarrow$ raw chunk & $94.71 \pm 0.58$ & $-1.01$ \\
\midrule
w/o FiLM                      & $92.99 \pm 0.96$ & $-2.73$ \\
CLIP $\rightarrow$ MiniLM      & $95.61 \pm 1.03$ & $-0.11$ \\
\bottomrule
\end{tabular}
\end{table}
\begin{figure}[t]
\centering
\begin{tikzpicture}[
  img/.style={anchor=north west, inner sep=0pt, outer sep=0pt},
  lab/.style={anchor=south west, fill=white, fill opacity=0.85, text opacity=1,
    text=black, inner sep=1pt, rounded corners=0.8pt, font=\footnotesize}]
\node[img] (a) at (0,0)
  {\includegraphics[width=0.485\columnwidth]{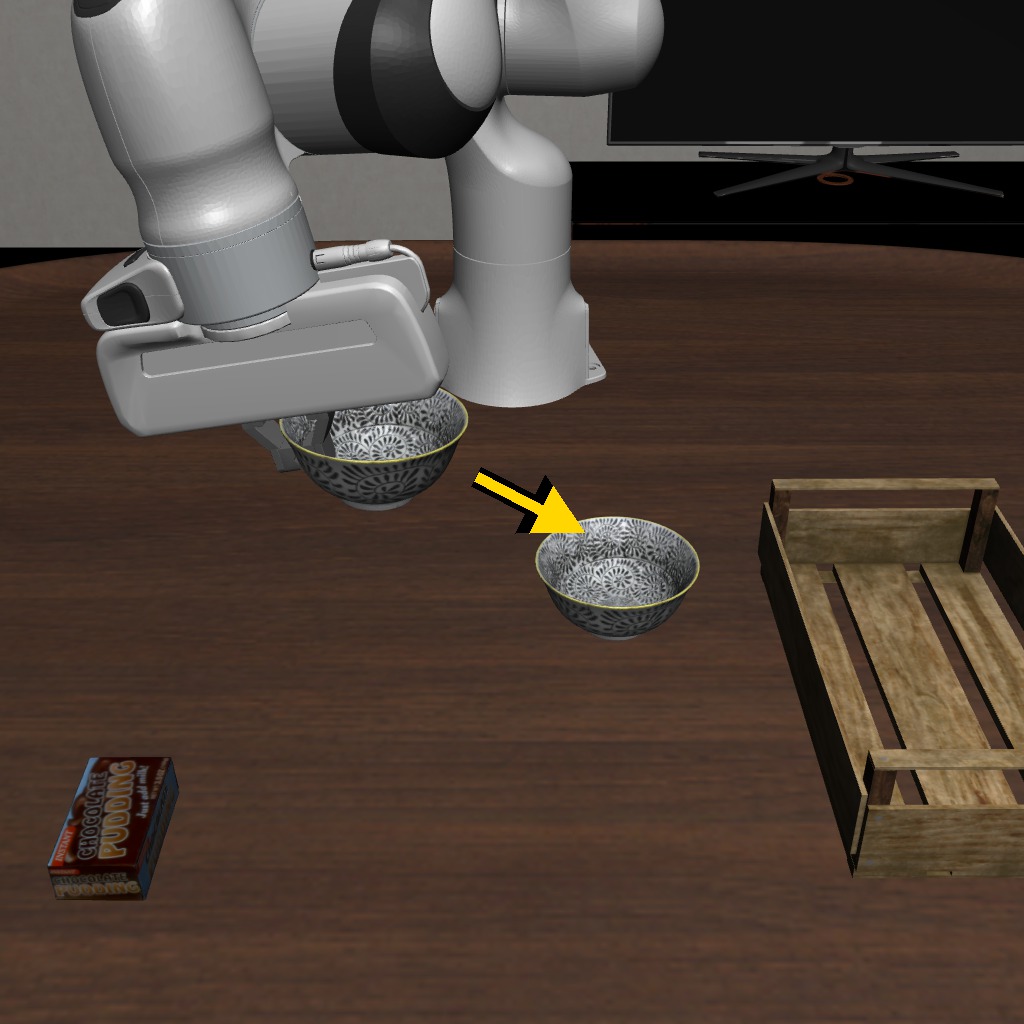}};
\node[lab] at ([shift={(1.2pt,1.2pt)}]a.south west) {(a)};
\node[img] (b) at ([xshift=0.02\columnwidth]a.north east)
  {\includegraphics[width=0.485\columnwidth]{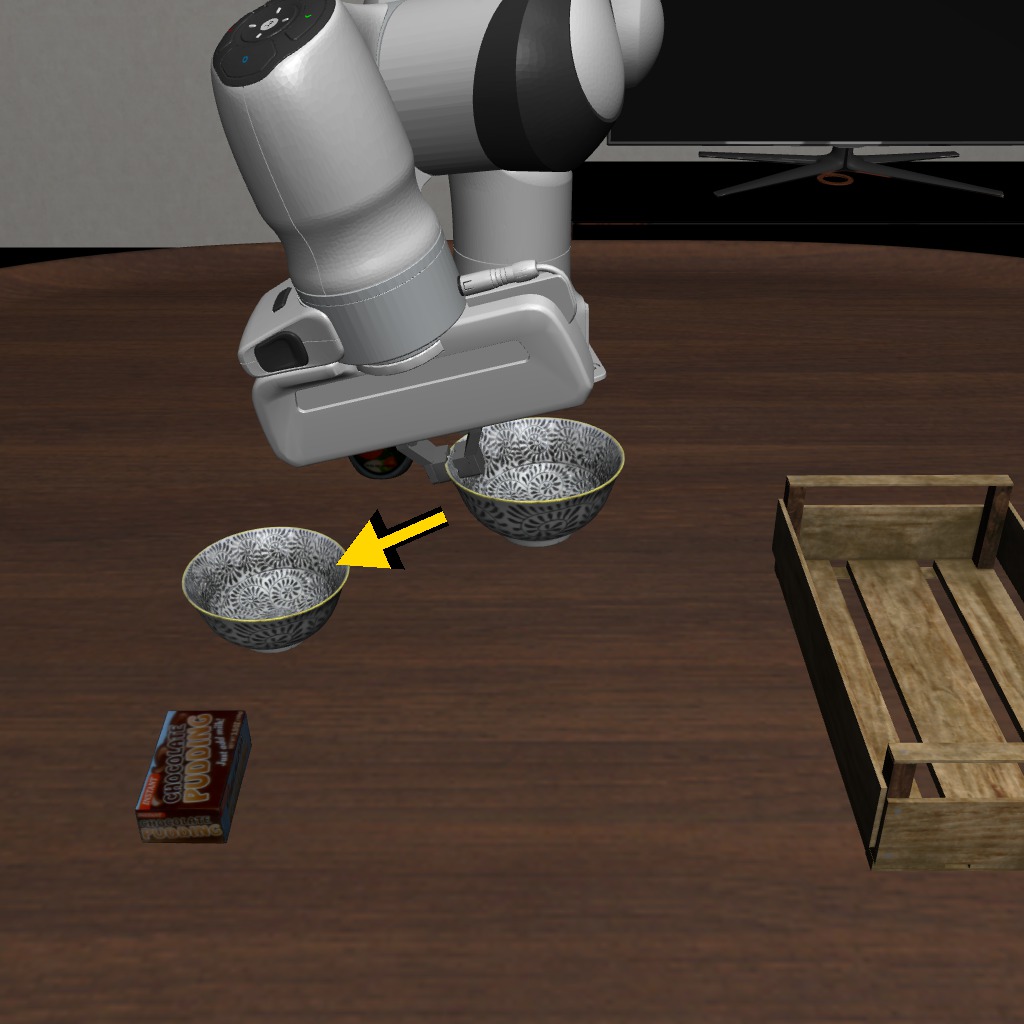}};
\node[lab] at ([shift={(1.2pt,1.2pt)}]b.south west) {(b)};
\end{tikzpicture}
\caption{Two tasks of living-room scene 4 in LIBERO-90, seen from the
external camera while the first bowl is carried (arrow). Both start from the
same layout with two identical bowls, and their instructions differ only in
``left'' and ``right'': (a)~\emph{stack the left bowl on the right bowl and
place them in the tray}; (b)~\emph{stack the right bowl on the left bowl and
place them in the tray}.}
\label{fig:lr4}
\end{figure}

\subsubsection{Effect of the Alignment Objective}
\label{sec:coef}
Setting $\lambda = 0$ removes the alignment, so the behavior cloning loss
alone trains the visual encoder. The success rate then falls by
$6.35$~pp, while halving or doubling $\lambda$ changes it by at most
$0.93$~pp.
We also replace the alignment with the inverse-dynamics loss
of~\cite{lee2026aliasing}, which predicts the $H$ actions between $o_t$ and
$o_{t+H}$ from their visual features. The success rate is then $90.09\%$,
about the same as without the alignment. An auxiliary loss on the visual
encoder is thus not enough by itself.
The two tasks of living-room scene 4 (Fig.~\ref{fig:lr4}) show which
component lets the policy tell apart tasks that differ only in the
instruction.
SLOVA completes them in 99\% and 93\% of
rollouts, and its variants with MiniLM or without FiLM in at least 94\%.
Without the alignment, the rates fall to 55\% and 63\%. Completing both
tasks reliably thus depends on the alignment, not on CLIP or on
FiLM.\looseness=1

The alignment does not need a pretrained action encoder.
Pretraining the auto-encoder on the action chunks and freezing it, as
VQ-BeT does~\cite{lee2024vqbet}, gives $95.16\%$, about the same as SLOVA.
Training it jointly with the policy therefore loses nothing. It also removes
a separate pretraining stage, which would need its own schedule.
With the raw action chunk as the target, the success rate is $94.71\%$, so
most of the alignment's gain does not depend on the auto-encoder.

\subsubsection{Effect of Language Conditioning}
\label{sec:text}
Without FiLM, the instruction reaches the policy only through the
instruction token of the decoder, and the success rate falls by
$2.73$~pp. The drop concentrates on the 33 tasks whose instruction differs
from that of another task in the same scene by a single word. These tasks
lose $5.54$~pp on average, against $1.11$~pp for the other 57.

We use CLIP rather than the MiniLM sentence encoder~\cite{wang2020minilm} of
BAKU because CLIP
keeps apart instructions that differ only in word order or in one spatial
word. For the two instructions of Fig.~\ref{fig:lr4}, the
cosine distance is $0.03592$ with CLIP and $0.00073$ with MiniLM. Of the 19
pairs of tasks in one scene whose instructions differ in one spatial word,
CLIP places all 19 further apart than MiniLM does. On LIBERO-90, the two
encoders give nearly the
same success rate ($95.72\%$ against $95.61\%$), since each task there has one
fixed instruction and either encoder gives it a distinct embedding.

\begin{figure}[t]
\centering
\definecolor{rbA}{HTML}{8F8E88}\definecolor{rbB}{HTML}{86B6EF}%
\definecolor{rbC}{HTML}{2A78D6}\definecolor{rbD}{HTML}{104281}%
\definecolor{rbGrid}{HTML}{E1E0D9}\definecolor{rbAxis}{HTML}{898781}%
\begin{tikzpicture}
\pgfplotsset{
  rbpanel/.style={
    ybar=1.2pt, bar width=7.5pt, scale only axis, height=4.2cm,
    ymin=0, ymax=100, ytick={0,20,40,60,80,100},
    axis x line*=bottom, axis y line*=left,
    axis line style={rbAxis, line width=0.4pt},
    ytick style={rbAxis, line width=0.4pt}, xtick style={draw=none},
    ymajorgrids, grid style={rbGrid, line width=0.4pt},
    tick label style={font=\footnotesize, text=black},
    label style={font=\footnotesize},
    xtick=data, clip=false, area legend,
    typeset ticklabels with strut,
    nodes near coords={\pgfmathprintnumber[fixed, fixed zerofill,
      precision=1]{\pgfplotspointmeta}},
    every node near coord/.append style={font=\footnotesize, rotate=90,
      anchor=west, inner sep=1pt, text=black},
  },
}
\begin{axis}[rbpanel, name=cam, width=4.70cm,
  symbolic x coords={o20,o40,a30}, enlarge x limits=0.22,
  xticklabels={orbit $20^\circ$, orbit $40^\circ$, aim-off $30^\circ$},
  ylabel={Success rate (\%)}, xlabel={(a) Camera pose},
  legend to name=rblegend,
  legend style={draw=none, font=\footnotesize, legend columns=2,
    /tikz/every even column/.append style={column sep=10pt}},
  legend cell align={left},
  legend image code/.code={\fill[#1] (0pt,-2.5pt) rectangle (7.5pt,4pt);}]
\addplot[fill=rbA, draw=none] coordinates {(o20,82.87) (o40,76.11) (a30,66.85)};
\addlegendentry{w/o alignment}
\addplot[fill=rbB, draw=none] coordinates {(o20,72.50) (o40,31.39) (a30,8.89)};
\addlegendentry{w/o bidir.\ attention}
\addplot[fill=rbC, draw=none] coordinates {(o20,72.69) (o40,41.20) (a30,22.59)};
\addlegendentry{SLOVA}
\addplot[fill=rbD, draw=none] coordinates {(o20,93.06) (o40,91.94) (a30,82.50)};
\addlegendentry{SLOVA $+$ re-rendering}
\end{axis}
\begin{axis}[rbpanel, name=joint, width=2.55cm,
  at={($(cam.south east)+(0.4cm,0)$)}, anchor=south west,
  symbolic x coords={j1,j3}, enlarge x limits=0.4,
  xticklabels={$0.1$ rad, $0.3$ rad}, yticklabels={},
  xlabel={(b) Initial joint state}]
\addplot[fill=rbA, draw=none] coordinates {(j1,39.35) (j3,6.30)};
\addplot[fill=rbB, draw=none] coordinates {(j1,66.39) (j3,10.00)};
\addplot[fill=rbC, draw=none] coordinates {(j1,56.39) (j3,10.19)};
\end{axis}
\node[anchor=south] at ($(cam.north west)!0.5!(joint.north east)+(0,0.55cm)$)
  {\pgfplotslegendfromname{rblegend}};
\end{tikzpicture}
\caption{Robustness on 18 tasks of LIBERO-90, 20 rollouts per task, mean
over three seeds: (a) camera perturbations; (b) initial-joint-state noise.
The variants remove the alignment or the bidirectional attention from SLOVA.
The last policy is SLOVA trained on demonstrations re-rendered from random
camera poses, and it is not evaluated with initial-joint-state noise.}
\label{fig:robust}
\end{figure}
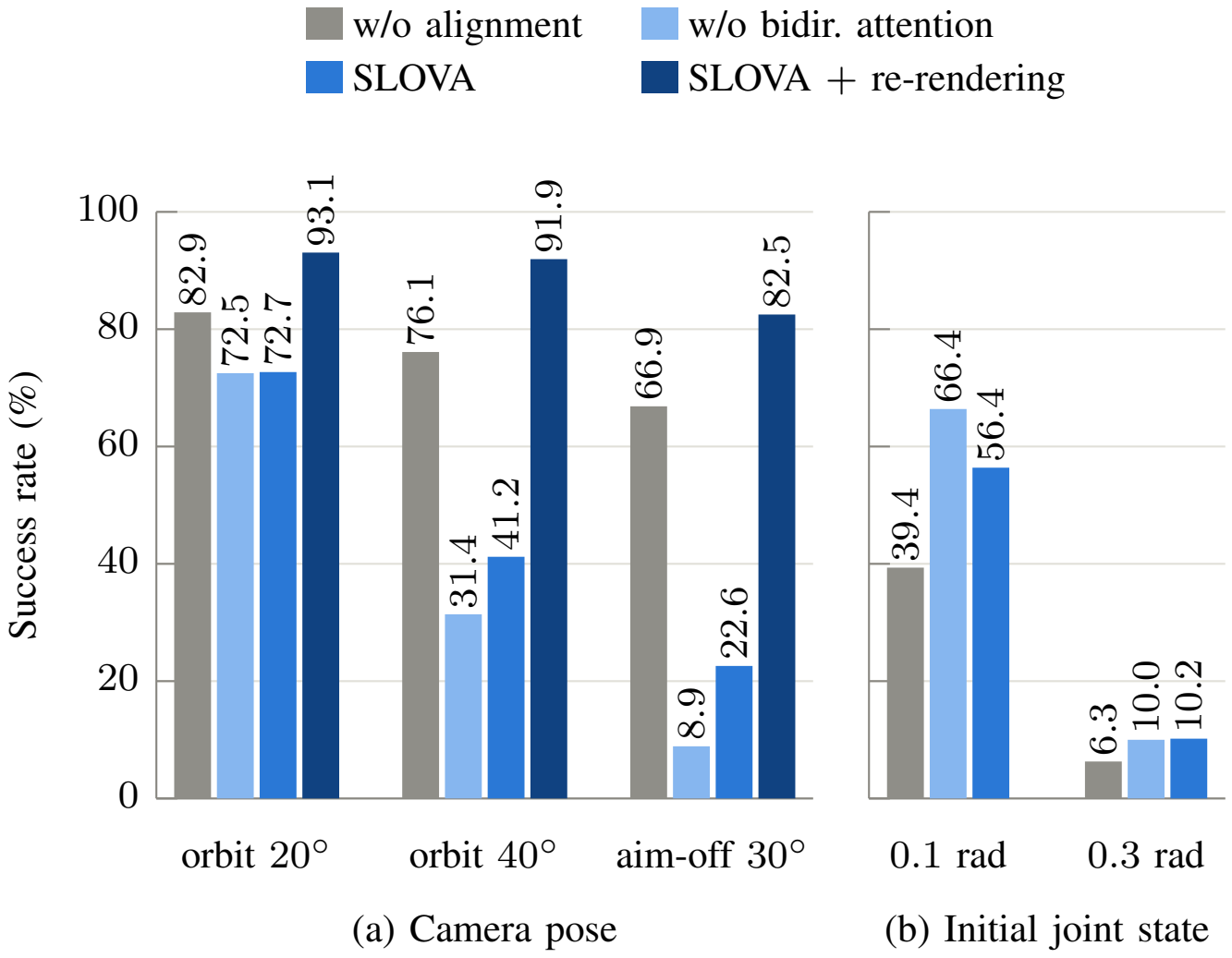
\input{fig_real_rollouts}

\subsection{Robustness Analysis}
\label{sec:robust}

\subsubsection{Gain and Cost of the Alignment}
\label{sec:cost}

Because the alignment reshapes the visual encoder, we also test the policy
when its visual input or initial state moves out of distribution.
Fig.~\ref{fig:robust} compares four policies under two kinds of camera
perturbation and two magnitudes of initial-joint-state noise.
An \emph{orbit} shift moves the
external camera in azimuth around the workspace point it already looks at
and re-aims it there. The objects stay in frame, so this axis measures
viewpoint generalization. An \emph{aim-off} rotation turns the camera about
its own center, here by $30^\circ$.
Beyond about $20^\circ$, it points
the camera away from the task, so this axis measures tolerance to losing
sight of the scene.
Initial-joint-state noise adds zero-mean Gaussian noise with a standard
deviation of $0.1$ or $0.3$~rad to each of the robot's seven joints after
the reset.
Each
condition is run on a fixed subset of 18 tasks, every fifth task of
LIBERO-90, which spans every scene family and is the same for every policy.
Without perturbation, with 50 rollouts per task, SLOVA succeeds on these
tasks in $95.78\%$ of the rollouts and the policy without the alignment in
$85.41\%$.

The alignment helps on the joint axis and costs heavily on both camera
axes. On the
initial joint state, where the arm starts somewhere the demonstrations never
visited and the policy has to recover, it raises success by $17.04$~pp at
$0.1$~rad. Orbiting the camera by
$40^\circ$ leaves the policy without the alignment at $76.11\%$ and SLOVA at
only $41.20\%$, and the $30^\circ$ aim-off leaves them at $66.85\%$ and
$22.59\%$.

\subsubsection{Gain and Cost of Bidirectional Attention}
With the alignment in place, bidirectional attention raises success by
$9.81$~pp at orbit $40^\circ$ and by $13.70$~pp under aim-off, and leaves
it nearly unchanged at orbit $20^\circ$ ($+0.19$~pp).
It lets the external-camera token attend to the wrist-camera and
proprioception tokens, so a degraded external view can draw on them.
On the joint axis, it changes success by $-10.00$~pp at $0.1$~rad and
$+0.19$~pp at $0.3$~rad.

\subsubsection{Repair by Demonstration Re-Rendering}
\label{sec:rerender}

The demonstrations were all recorded from one camera pose, so nothing in
training asks the aligned features to be viewpoint-invariant. Each stored
LIBERO frame carries the full simulator state, so each demonstration can be
re-rendered exactly from one randomly drawn camera pose, held fixed for the
whole demonstration. The camera orbits the workspace point by an azimuth
drawn uniformly within $\pm 30^\circ$ and an elevation within $\pm 12^\circ$,
and its distance is scaled by a factor drawn from $[0.9, 1.1]$. The aim
point is shifted by Gaussian noise with a standard deviation of $2$~cm.
Re-rendering all 669k frames of LIBERO-90 takes about
9~min.

Training on the re-rendered demonstrations restores success under camera
shifts.
At orbit $40^\circ$, SLOVA goes from $41.20\%$ to $91.94\%$, at orbit
$20^\circ$ from $72.69\%$ to $93.06\%$, and under aim-off from $22.59\%$ to
$82.50\%$.
Orbit $40^\circ$ lies $10^\circ$ outside the azimuth range used in
training. Measured against the re-rendered policy's own $93.56\%$ without
perturbation, the orbit shifts now cost less than $2$~pp and aim-off about
$11$~pp.

\subsection{Real-World Experimental Results}
\label{sec:real}

\input{fig_real_setup}
\begin{table}[t]
\caption{Real-world results, 20 trials per task and policy. The lower block
counts failures by type in each scene.}
\label{tab:real}
\centering
\begin{tabular}{lccc}
\toprule
task & SLOVA & w/o alignment & BAKU \\
\midrule
\multicolumn{4}{l}{\emph{scene 1}} \\
sponge $\rightarrow$ bowl        & 20/20 & 20/20 & 20/20 \\
sponge $\rightarrow$ basket      & 20/20 & 20/20 & 18/20 \\
toothpaste $\rightarrow$ bowl    & 12/20 & 11/20 & 10/20 \\
toothpaste $\rightarrow$ basket  & 11/20 &  9/20 &  8/20 \\
face wash $\rightarrow$ bowl     & 15/20 & 12/20 & 12/20 \\
face wash $\rightarrow$ basket   & 16/20 & 14/20 & 12/20 \\
subtotal                         & 94/120 & 86/120 & 80/120 \\
\midrule
\multicolumn{4}{l}{\emph{scene 2}} \\
left bowl on right bowl          & 19/20 & 17/20 & 16/20 \\
right bowl on left bowl          & 19/20 & 16/20 & 16/20 \\
subtotal                         & 38/40 & 33/40 & 32/40 \\
\midrule
\textbf{total} & \textbf{132/160} & \textbf{119/160} & \textbf{112/160} \\
               & \textbf{82.5\%} & \textbf{74.4\%} & \textbf{70.0\%} \\
\midrule
\multicolumn{4}{l}{\emph{failures by type, scene 1}} \\
wrong object         & 25 & 28 & 31 \\
right object, failed &  1 &  6 &  9 \\
\multicolumn{4}{l}{\emph{failures by type, scene 2}} \\
wrong object         &  0 &  5 &  5 \\
right object, failed &  2 &  2 &  3 \\
\bottomrule
\end{tabular}
\end{table}

\subsubsection{Experimental Setup}
\label{sec:platform}

We evaluate on eight real-world tasks; Fig.~\ref{fig:real_rollouts} shows
rollouts of our method on three of them.
The platform is a pair of SO-101 arms, a leader used for teleoperated
collection and a follower used for both collection and evaluation. It also
has a fixed external camera and a wrist camera (Fig.~\ref{fig:real_setup}).
The arms are low-cost and are controlled through the open-source LeRobot
library~\cite{cadene2026lerobot}.
Actions are absolute position targets for the follower's five joints and
its gripper. Both camera images are resized from $640\times480$ to
$128\times128$.

The scenes are kitchen tabletops
with everyday objects rather than blocks, chosen so that the grasp dimension
of every object falls inside the gripper's measured envelope.
The eight tasks are set in two scenes. Scene 1 holds three source objects
(a sponge, a toothpaste tube and a face-wash tube) at three marked
positions, together with a bowl and a basket that never move.
Scene~1 thus gives six
tasks of the form \emph{put the \{sponge, toothpaste, face wash\} in the
\{bowl, basket\}}.
The two tubes are similar in size and shape and differ mainly in the
printing on their bodies. Scene 2 recreates the bowl stacking of the two
simulated tasks in Fig.~\ref{fig:lr4}. It holds two visually identical bowls,
and its two tasks, \emph{put the \{left, right\} bowl on the \{right, left\} bowl},
differ only in the spatial words. We collected 30 demonstrations per task,
240 in total, comprising 55\,886 frames.

The \emph{arrangement} of the three source objects is permuted once per
round, cycling through all six permutations. The policy must therefore find
the object the instruction names rather than reach to a remembered place.
Each arrangement accounts for five of the 30 demonstrations of each scene-1
task.
In evaluation, a round runs every task once, and over 20 rounds each
scene-1 task meets every arrangement three or four times.
Each source object is placed with a random \emph{offset} from its marked
position, uniform over $\pm 3$~cm laterally and $\pm 2$~cm in depth, and
each scene-2 bowl with $\pm 2$~cm in both directions. The offsets are
comparable to the objects' own widths. Object orientation is held fixed.

\label{sec:protocol}

Three policies are compared.
The baseline is BAKU~\cite{haldar2024baku} in its published
real-world configuration: MiniLM text encoder, 10~Hz control, chunks of 20
actions, and 200k steps at batch 64.
Our policy uses the configuration of Table~\ref{tab:hparams}, except that
it runs at 30~Hz with chunks of 15 actions and is trained for 30k steps at
batch 384. A chunk then spans $0.5$~s, the same horizon as the 10-step
chunks on LIBERO. BAKU and our policy are
complete systems rather than an ablation of the objective. The third
policy, our method without the alignment ($\lambda = 0$), is otherwise
trained in the same way and so isolates the effect of the objective.

The three policies are evaluated in the same session, interleaved: within a
round, each task is run once by each policy under the same arrangement, so
every comparison is paired on task and round. The operator who scores the
outcomes does not know which policy produced a rollout. Each failure is
scored by the object the arm reaches for, or by the nearer one if the
gripper closes between two objects. It is
either a wrong object or the right one, which the arm then fails to grasp,
drops, or leaves on the rim of the container or half outside it.\looseness=1

\subsubsection{Real-World Multi-Task Manipulation Performance}
\label{sec:realres}

As Table~\ref{tab:real} shows, our method succeeds in $82.5\%$ of
the trials and BAKU in $70.0\%$, a difference of $+12.5$~pp. Of the 160
pairs, 30 have different outcomes for our method and BAKU, and 25 of these
favor our method. Without the alignment, our method succeeds in $74.4\%$ of
the trials.

\subsubsection{Failure Analysis}
\label{sec:attrib}

Table~\ref{tab:real} splits the failures by type and scene. Our method
fails in 28 trials, and in 25 of them it reaches for a wrong object, all
in the four scene-1 tasks that name one of the two tubes. These errors
concentrate in the arrangements that place the named tube in the middle
position, where our method succeeds in 10 of 27 trials, against 44 of 53
elsewhere.
That position lies directly below the external camera, which sees a tube
there from the top, with almost none of its printing in view (the toothpaste
in Fig.~\ref{fig:real_setup}, top left).
With only five demonstrations per arrangement, what little of the printing
remains visible may also be harder to learn.\looseness=1

Compared with BAKU, our method fails in 20 fewer trials, 11 fewer on a
wrong object and 9 fewer on the right one. Without the alignment, our method
fails in 13 more trials, 8 more on a wrong object and 5 more on the right
one.
In scene 2, our method never reaches for the wrong bowl, while BAKU and our
method without the alignment each do so five times. As in simulation, the alignment
raises the success rate on both tasks.
The alignment thus reduces both types of failure.\looseness=1

\section{Conclusion}
\label{sec:conclusion}

In this paper, we presented SLOVA, a lightweight encoder--decoder policy that learns
many language-conditioned manipulation tasks from demonstrations. Its encoder
embeds the external- and wrist-camera images with a shared ResNet-18 and
conditions their features on the instruction through FiLM.
A frozen CLIP text encoder embeds the instruction. The decoder, a
transformer whose attention is bidirectional within a timestep, feeds an MLP
action head that predicts a chunk of actions.
Alongside behavior cloning, SLOVA is trained with a visual-action alignment
objective. It asks the
visual features of each observation to identify, among the action chunks of
a batch, the one that follows it. Each chunk is represented by the latent of an
action auto-encoder trained jointly with the policy.

We evaluated SLOVA on the five LIBERO suites in simulation and on real-world
pick-and-place tasks with a low-cost arm. It reaches the highest average
success among the compared methods in simulation, and in the real world it
succeeds more often than BAKU.
In simulation,
the alignment raises success when the initial joint state of the arm is
perturbed, but it makes the policy more sensitive to the pose of the
external camera. Bidirectional attention reduces this sensitivity, and
training on demonstrations re-rendered from varied camera poses repairs it.

\section{Discussion: Limitations and Future Works}
\label{sec:limitations}

\paragraph*{Camera pose}
The sensitivity to the camera pose is repaired only in simulation, because
real-world demonstrations cannot be re-rendered. In the real world, the
external camera should therefore stay at its collection pose. A fixed mount
keeps it there, as in our real-world tests. Checking the live image against
a frame recorded during data collection can guide a moved camera back to
this pose. Future work
will study collecting real-world demonstrations from several camera poses,
or synthesizing new views, to remove this restriction.

\paragraph*{Action head}
We evaluate the alignment only with a deterministic action head that
regresses the action chunk. The objective acts on the visual features alone,
so it can be added unchanged to policies with diffusion or flow-matching
heads. Their losses also reach the visual encoder only through the action
head. Whether the alignment helps such policies is untested and is left to future work.

\paragraph*{Action target}
Both alignment targets we evaluate come from the training demonstrations:
the pre-quan\-ti\-za\-tion latent of the residual VQ-VAE of
VQ-BeT~\cite{lee2024vqbet} and the raw action chunk. The alignment loss
needs the target only as a vector and passes no gradient to it. A
representation learned on other data can therefore also serve as the
target, for example the tokens of a pretrained action tokenizer such as
FAST~\cite{pertsch2025fast}, embedded as a vector. Future work will compare
such targets with ours to test whether learning the target on other data
helps the alignment.

\bibliographystyle{IEEEtran}
\bibliography{refs}

\end{document}